\documentclass[10pt,twocolumn,letterpaper]{article}
\usepackage[pagenumbers]{cvpr}

\definecolor{cvprblue}{rgb}{0.21,0.49,0.74}
\usepackage[breaklinks,colorlinks,allcolors=cvprblue]{hyperref}

\def\confName{CVPR}
\def\confYear{2027}

\title{Film2World: Reconstructing Worlds from Edited Films through Semantic and Geometric Reasoning}

\author{
Yijiang Liu$^{1}$ \qquad Jie Fan$^{2}$ \qquad Takehiko Nagakura$^{1}$\\
$^{1}$Massachusetts Institute of Technology\\
$^{2}$Google
}

\begin{document}
\maketitle
\begin{abstract}
Film editing breaks continuous camera motion, visual overlap,
and complete scene coverage, making conventional 3D
reconstruction difficult. However, films do not skip information
at random. Through shot selection, editing, and narrative,
they deliberately organize limited observations, allowing
viewers to understand space and events even without the full image. Reconstructing this space requires semantic
interpretation alongside geometric inference.

We present Film2World, a framework in which semantic world
modeling and geometric reconstruction guide each other to
build a shared world of scene geometry, human motion,
and cameras from films. A vision-language model (VLM)
builds an initial programmable world through rendering and
comparison, using per-shot camera trajectories and intrinsics
from geometric reconstruction. Two complementary paths
connect this world with image evidence. The object-based path
uses shared object identities to select shots for incremental
joint reconstruction and verify their alignment. The
setting-based path binds structural directions in the images
to the shared world, providing constraints on camera
orientation. These geometric measurements restrict subsequent VLM refinement to unconstrained camera degrees of freedom, preserving measured intra-group camera relationships by construction. Aligned point clouds provide observed detail, while incremental video inpainting fills gaps and integrates the 3D points into the shared world. Evaluation against film observations and real filming locations demonstrates coherent recovery of geometry and spatial relationships.
\end{abstract}
\section{Introduction}
\label{sec:introduction}

Films do not show a world continuously. Through shot
selection and editing, they omit much of its space and time,
yet viewers can form a broadly shared understanding of where
people and objects are and what happens between them.
Reconstructing this implied space would turn a fixed sequence
of views into a shared world whose spatial relationships can
be inspected and whose events can be observed from new
viewpoints. More broadly, it offers a way to organize the
people, actions, and environments recorded in films into
structured spatial data.

The observations provided by a film are shaped by its
narrative rather than by the requirements of geometric
reconstruction. Editing, close-ups, selective focus, motion,
and occlusion make geometric evidence incomplete and uneven
across shots. Geometry can often be recovered within a shot,
but placing separate shots in a shared world becomes
ambiguous when they reveal few common surfaces. Relating
these observations requires semantic interpretation of
recurring people, objects, and their surroundings.

A vision-language model (VLM) uses this context to establish
an initial scene layout and cross-shot relationships.
Geometric reconstruction measures and refines these
relationships, constrains camera and object placement,
and supplies observed surface detail.

We organize this evidence around two complementary sources:
the spatial structure of the setting and objects that recur
across shots. Walls, openings, and other scene structures
provide perspective cues about how a camera is oriented
within a space. Recurring objects connect views through
shared identity and visible geometry, even when their
framing and surrounding context change.

We introduce Film2World, which uses semantic interpretation
to connect these two sources of evidence and geometric
reconstruction to measure and test their relationships.
The resulting constraints guide updates to a shared world,
while aligned point clouds supply observed surface detail.

Our contributions are threefold. First, we present a
framework that reconstructs a shared world of scene geometry,
human motion, and cameras from edited films through
reciprocal semantic and geometric guidance. Second, we
develop complementary mechanisms that use recurring object
identities to propose and verify joint reconstructions,
and semantically bound structural directions to constrain
camera orientation. Third, we assemble a film--scan reference
collection linking candidate cinematic scenes to independent
surveys of real filming locations, providing a resource
for external spatial comparison alongside evaluation
against the film observations.

\begin{figure}
    \centering
    \includegraphics[width=1\linewidth]{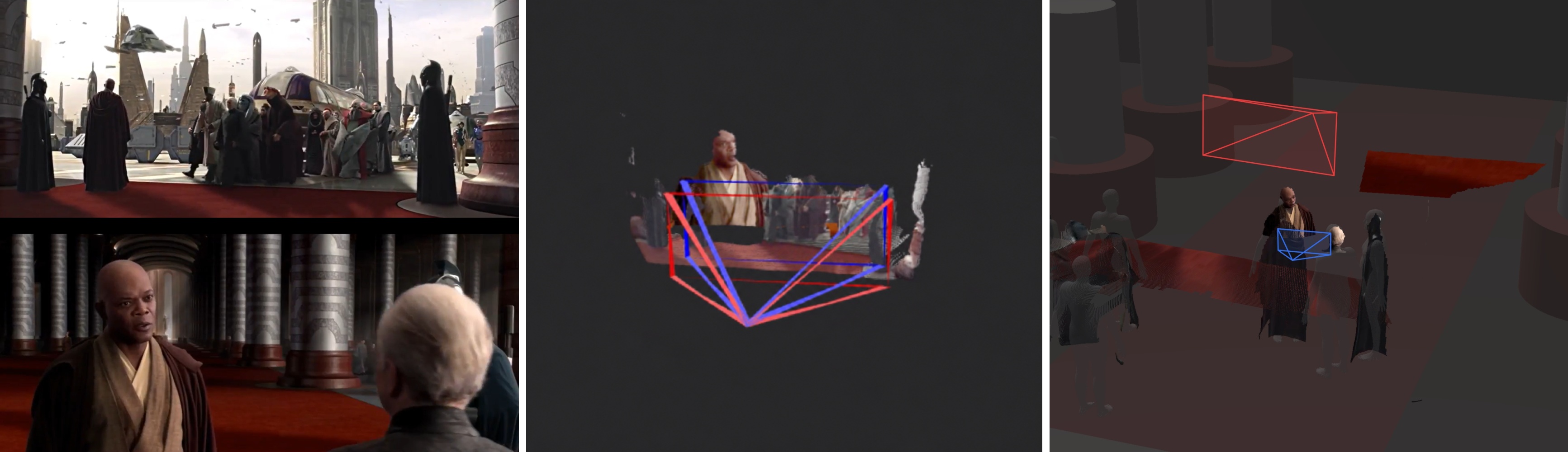}
    \caption{
Cross-shot world reconstruction.
Left: two views from an film.
Middle: VGGT places the views at overlapping camera positions.
Right: Film2World recovers their spatial relationship
within a shared scene.}
    \label{fig:placeholder}
\end{figure}
\section{Background}
\label{sec:background}

\paragraph{Cinematic space and cross-shot understanding.}
Research on narrative comprehension describes how viewers maintain a situation model of characters, locations, actions, and goals, updating it as events unfold~\cite{zacks2009segmentation}. Studies of continuity editing show that action continuity helps organize events across cuts~\cite{magliano2011continuity}, while the attentional theory of cinematic continuity explains how editing guides visual attention and perceptual expectations between shots~\cite{smith2012continuity}. Computational movie understanding organizes these observations through character identities, scene boundaries, actions, locations, and cinematic style. MovieNet provides annotations across these levels, supporting the study of relationships within edited films~\cite{huang2020movienet}. For 3D human understanding, Pavlakos et al.~\cite{pavlakos2022shots} treat shots of the same scene as complementary observations of a person and jointly recover human meshes across cuts. Together, these studies motivate using recurring entities and event context to connect film observations. Film2World uses these relationships to construct a shared spatial representation of the setting, people, and cameras.

\paragraph{Multi-view geometry and scene registration.}
Structure from motion recovers cameras and scene structure through feature matching, incremental registration, and reprojection optimization~\cite{schonberger2016sfm}. Learned reconstruction methods jointly infer geometry and relationships between views. DUSt3R predicts dense point maps~\cite{wang2024dust3r}; MASt3R combines point-map prediction with learned local features for image matching~\cite{leroy2024mast3r}; and VGGT estimates cameras, depth, point maps, and tracks from multiple images~\cite{wang2025vggt}. Pi3X additionally accepts camera poses, intrinsics, and depth as conditioning inputs~\cite{pi3xcode}. MonST3R extends point-map reconstruction to dynamic scenes by estimating geometry over time~\cite{zhang2025monst3r}. At the scene level, SGAligner combines object geometry, attributes, and relationships to align scene graphs and support point-cloud registration~\cite{sarkar2023sgaligner}. Film2World connects these geometric capabilities to film semantics: shared object identities guide incremental joint reconstruction and verification, while structural directions in the setting constrain camera orientation.

\paragraph{Semantic reasoning and programmable worlds.}
Video-based spatial reasoning evaluates how multimodal models recover relationships such as relative direction and distance from visual observations. Thinking in Space introduces VSI-Bench to study these abilities across spatial tasks~\cite{yang2025space}. Structured scene representations turn recovered relationships into explicit geometry. SceneScript predicts scenes as sequences of commands describing architectural elements and objects from encoded visual data~\cite{avetisyan2024scenescript}. Thinking in Blender reconstructs a single image as an editable Blender program, progressively refining geometry, materials, composition, and lighting through a VLM-driven process~\cite{he2026blender}. Such representations make scene structure available for inspection, rendering, and revision. Film2World uses a programmable world to connect observations across an edited sequence. Named objects, human states, and shot cameras share a coordinate system, allowing semantic decisions to guide geometric measurements and those measurements to guide subsequent scene revisions.

\paragraph{Generative scene completion.}
Generative models provide additional views and appearance for reconstruction from limited observations. CAT3D generates views at specified cameras using multi-view diffusion and reconstructs a 3D scene from the resulting images~\cite{gao2024cat3d}. SpatialCrafter combines camera-controlled video generation with feed-forward Gaussian reconstruction to build scenes from sparse observations~\cite{zhang2025spatialcrafter}. For existing geometry, TEXTure accumulates generated appearance in a texture map across viewpoints~\cite{richardson2023texture}, while TexFusion coordinates diffusion across rendered views to synthesize surface textures~\cite{cao2023texfusion}. These approaches connect image generation with persistent 3D representations. Film2World starts from aligned film observations and a shared scene, renders the available points, and completes the remaining gaps through video inpainting. Accepted generated points are integrated into the cloud and provide observations for subsequent completion steps.


\section{Method}
\label{sec:method}

\begin{figure*}[t]
    \centering
    \includegraphics[width=0.95\linewidth]{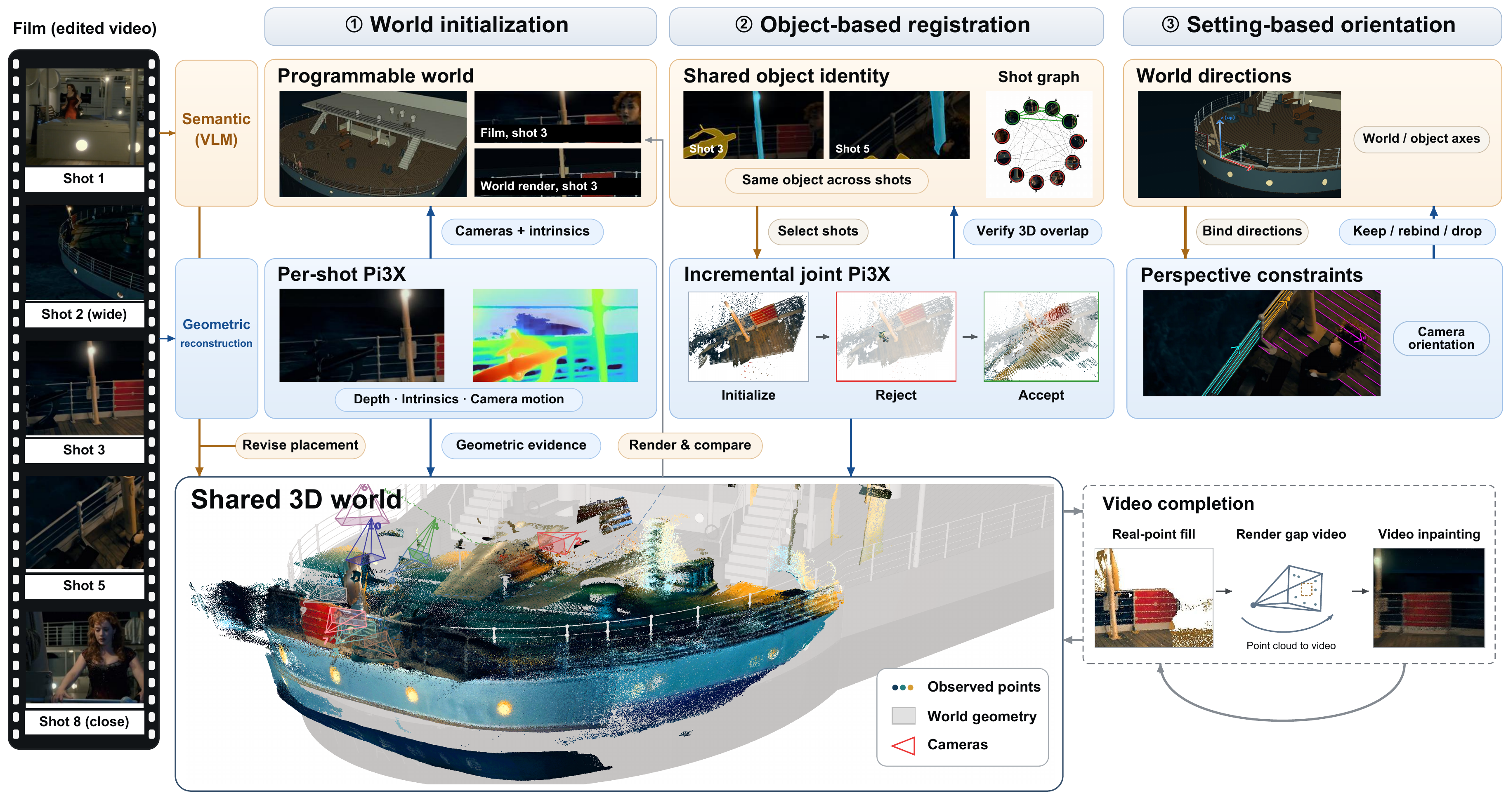}
    \caption{
Overview of Film2World. Semantic reasoning and geometric reconstruction
interact through world initialization, object-based registration,
and setting-based orientation. Their evidence guides camera and scene
review in a shared 3D world, followed by incremental gap completion.
}
    \label{fig:pipeline}
\end{figure*}

\subsection{Overview}
\label{sec:overview}

Given a film clip containing multiple shots, we reconstruct a
shared 3D world with scene geometry, moving SMPL bodies, and
per-frame cameras. We first obtain shot-level geometry and
construct an initial programmatic world through VLM reasoning
and render-and-compare updates.

We connect the world to image evidence through two complementary
paths. The object-based path uses shared identities to select
shots for joint reconstruction and uses the geometry of shared
static objects to verify their relative placement. The
setting-based path uses perspective lines to recover camera
directions, with semantic bindings relating those directions
to the shared world. The two paths use shared identity and structural direction as
complementary cues from scene elements.

World review combines these constraints to refine the remaining
camera and scene parameters, followed by observation integration
and gap completion (\cref{fig:pipeline}).

\subsection{Building a shared world}
\label{sec:world}

\paragraph{Shot-level geometry.}
We split the clip into shots using a cut detector and VLM verification.
Pi3X~\cite{pi3} reconstructs each shot independently, producing
per-frame depth, confidence, intrinsics, and camera poses in a
shot-local coordinate system.
We fit a pinhole camera to the predicted per-pixel rays and retain
frames whose fitting residual passes the camera-consistency test.

\paragraph{World construction.}
The VLM receives the film frames together with the estimated
intrinsics and camera trajectories.
It places each shot trajectory in the shared world through one
similarity transform: rotation, translation, and uniform scale.
This reduces camera placement from a per-frame task to a per-shot
task, directing semantic reasoning toward scene layout, cross-shot
relations, and story time.

The VLM writes a programmable scene containing named objects and
people.
It renders the scene from the placed cameras, compares the results
with the film frames, and updates the scene.
Dynamic objects and people have keyframed states interpolated
along a shared story timeline.
At each cut, the VLM identifies any elapsed or overlapping story
time; these offsets determine the temporal placement of the shots.

\paragraph{People.}
People are difficult for a VLM to build by itself, yet much of the
evidence in a film comes from them: body size sets the metric scale,
actions tie shots together across cuts, and the way a character is
framed indicates where the camera stands.
We therefore ground every person in a body model rather than letting
the VLM write bodies freely.
Each person is an SMPL~\cite{smpl} body.
In selected frames, NLF~\cite{nlf} detects the people and fits SMPL
shape and pose to each with the shot's intrinsics; the placed camera
of the shot then carries the fitted body into the shared world,
giving its position, orientation, pose, and shape.
The VLM assigns one identity to each person across shots, uses the
fitted bodies as keyframes, and corrects them during render-and-compare
where they disagree with the film.
Finally, every key pose is scored under the VPoser~\cite{vposer}
prior; an implausible pose is replaced by the closest plausible pose
that keeps the head, wrists, and ankles in place.

\paragraph{Cross-shot object identity.}
Each world object has a shared identity and a list of shots in
which it appears.
A separate VLM pass verifies these appearances and marks the
visible object regions.
SAM3~\cite{sam3} converts the marks into masks and tracks them
through each shot.
Regions labeled as lacking usable depth are excluded from the
geometric stages.

\subsection{Semantically anchored joint reconstruction}
\label{sec:joint}

Following the incremental registration structure of SfM, we use
shared object identities to propose candidate shots, joint
reconstruction to recover their cross-shot geometry, and shared
objects to verify the result.

\paragraph{Candidate selection and reconstruction.}
Shots sharing a named static object with sufficient image coverage
form candidate pairs.
We initialize a component from the pair with the largest shared
object area and reconstruct their frames jointly with Pi3X.
We then add shots incrementally, selecting the next shot by its
shared-object coverage with the accepted component.
The new shot is reconstructed together with the relevant accepted
shots, whose cameras enter Pi3X as pose conditions.

\paragraph{Object-based verification.}
For each shared object $o$, we lift its masked pixels from shots
$a$ and $b$ into the joint reconstruction, retaining
high-confidence points.
Let the resulting point sets be $P_a^o$ and $P_b^o$.
Their directed median nearest-neighbour distance is
\begin{equation}
d(P_a^o,P_b^o)
=
\operatorname{median}_{\mathbf p\in P_a^o}
\min_{\mathbf q\in P_b^o}
\|\mathbf p-\mathbf q\|_2.
\end{equation}
We compute this quantity in both directions and define
\begin{equation}
g_o =
\frac{
\min\!\left(
d(P_a^o,P_b^o),d(P_b^o,P_a^o)
\right)
}{z_o},
\end{equation}
where $z_o$ is the median camera-space depth of the participating
object points pooled from both shots, expressed in the joint
reconstruction's scale.
Taking the smaller directed distance accommodates partial
visibility; dividing by depth makes the score scale-invariant.
A smaller $g_o$ indicates closer agreement.

A registration is accepted when the relative gap is below a
threshold for all eligible shared objects, with support from
at least two objects.
The joint result is aligned to the accepted cameras before
verification.
Accepted shots extend the component; rejected shots remain
available to form another component.
This produces groups of shots with shared relative camera
poses and scales.

\subsection{Semantically bound perspective lines}
\label{sec:lines}

The setting provides orientation cues that complement object-based
registration. Structural edges can constrain how a camera faces
the scene even when they do not provide precise cross-shot point
correspondences. The VLM identifies families of parallel scene
edges and binds each family to a signed direction in the shared
world. This direction may be a world axis or an axis of a named
object with a known world orientation.

For a homogeneous vanishing point $\mathbf v_k$ and camera
intrinsics $K$, the corresponding unit direction in camera
coordinates is
\begin{equation}
\mathbf d_k =
s_k\frac{K^{-1}\mathbf v_k}
{\|K^{-1}\mathbf v_k\|_2},
\end{equation}
where $s_k\in\{-1,+1\}$ selects the sign given by the semantic
binding.
If $\mathbf a_k$ is its assigned unit direction in the world,
the camera-to-world rotation $R$ satisfies
$R\mathbf d_k=\mathbf a_k$.
Two nonparallel bound directions determine the rotation;
one leaves rotation about that direction free.

We check whether each line family supports a common vanishing
point, whether the angles between recovered directions match
those between their assigned world directions, and whether
the bindings preserve handedness.
Bindings are also checked against the relative cameras of
jointly reconstructed groups.
The VLM receives the conflicting measurements and image
overlays, and decides whether to keep, rebind, or remove
the affected line families.

\subsection{Reviewing cameras and world geometry}
\label{sec:review}

The review combines the relative cameras from joint
reconstruction, the orientations from perspective lines,
and the VLM's world layout.
A review unit is either a single shot or a jointly registered
group.
Its cameras and points move together, preserving the group's
internal camera relations.

The VLM inspects the original film, the rendered world,
the reconstructed points, and their overlays from the current
camera.
Oblique and top views show how the points and cameras sit
inside the world.
It first adjusts the unit's placement within the available
degrees of freedom.
When camera placement alone cannot resolve the mismatch,
it updates the relevant world objects or the depth of an
object in the shot reconstruction.

Group relations and direction constraints are held fixed
during placement.
When the image evidence calls for revising a constraint,
the VLM explicitly identifies the affected relation and
records its reason before updating it.
The scene is then rendered again.
Review proceeds over the units and repeats until their
placements and the world stabilize.

\subsection{Geometry-anchored gap completion}
\label{sec:completion}

After review, we incrementally fill gaps within the scene
space observed by the film.
Each iteration selects a camera path, completes its rendered
views, and integrates accepted points into the shared cloud.

\paragraph{Real observations first.}
The shot's own static points provide the initial rendering.
Points from other shots observing the same named objects
fill empty pixels, while points falling in front of the
shot's own surfaces are discarded.
The remaining gaps define the completion mask.

\paragraph{Video completion.}
A video inpainting model~\cite{vace} fills the masked regions
while preserving known pixels and excluding people.
The original film frame provides the appearance reference,
and a short VLM-generated setting description supplies
the text prompt.

\paragraph{3D integration.}
We estimate depth for the completed views and express it
in the shared world's scale using the existing geometry.
With the rendering cameras fixed, completed pixels are
back-projected into 3D.
Their depths are compared with the existing world geometry,
and their projections are checked against the real film
frames.
Points consistent with these references are added to the
shared cloud.
The updated cloud supplies the known geometry for the next
view, allowing completion to accumulate across iterations.
\section{Experiments}
\label{sec:exp}

We evaluate whether the reconstructed world explains the film's
visual observations and recovers the spatial relationships of real
filming locations. The evaluation covers clips from 11 different movies containing
changes in shot scale, reverse angles, moving people, selective
focus, and limited static overlap.
Section~\ref{sec:film_eval} examines agreement with film observations
across reconstruction stages;
Section~\ref{sec:location_eval} compares reconstructed layouts with
independent references from filming locations.

\paragraph{Implementation.}
All VLM stages use GPT-6 Astra with stage-specific tools.
We obtain shot geometry with Pi3X, object masks with SAM3, and
human bodies with NLF and SMPL.
Joint reconstruction uses the object-based verification described
in Section~\ref{sec:joint}.
Review allows up to eight steps per unit and three passes.
Model configurations, sampling settings, thresholds, and runtime
details are provided in the supplementary material.

\subsection{Agreement with Film Observations}
\label{sec:film_eval}

\begin{figure}
    \centering
    \includegraphics[width=1\linewidth]{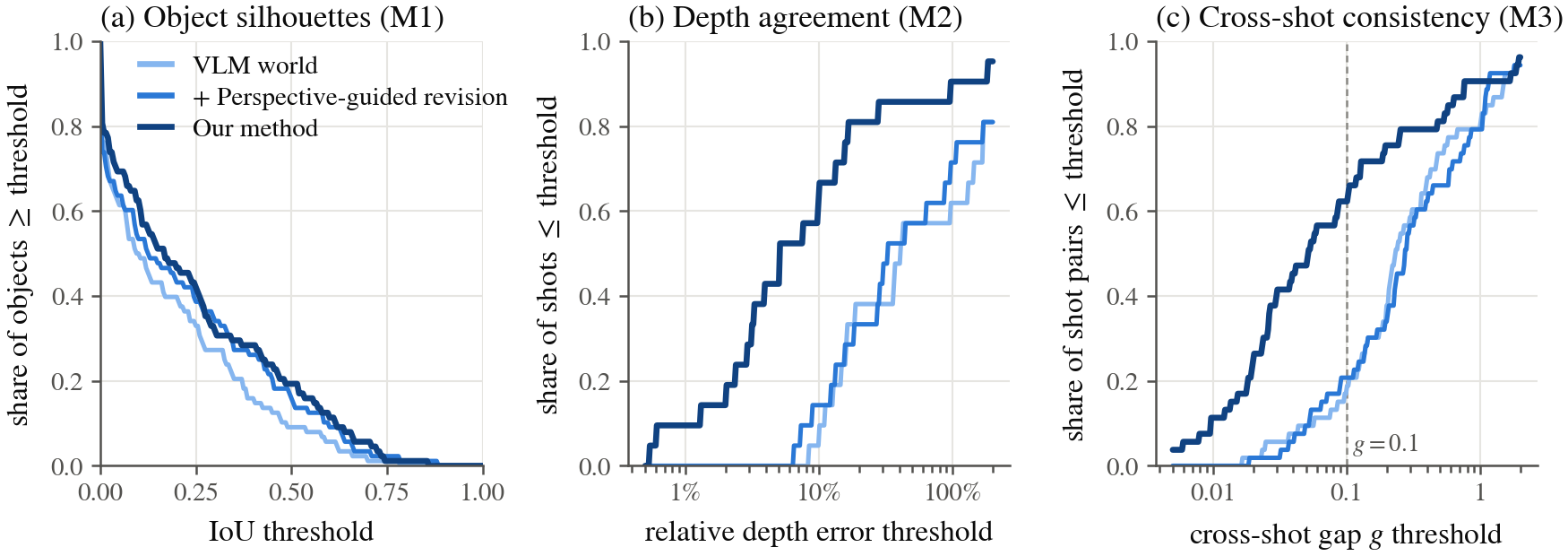}
    \caption{
        Agreement with film observations across reconstruction
        stages. Threshold curves show
        (a) static-object silhouette IoU,
        (b) per-shot depth discrepancy, and
        (c) cross-group pair--object consistency.
        Higher curves indicate better agreement in all panels.
        the dashed line marks $g=0.1$.
    }
    \label{fig:eval}
\end{figure}

We evaluate the shared world through object silhouettes, depth
agreement, and cross-shot consistency.
Figure~\ref{fig:eval} compares the initial world,
perspective-guided revision, and full method, using the same
evaluation frames and instances across stages.
Each curve reports the fraction of samples meeting a varying
threshold.

\paragraph{Object silhouettes (M1).}
We render each static object from the estimated shot cameras and
compare its silhouette with the corresponding SAM3 mask.
Frame-level IoUs are averaged within each shot--object instance.
Figure~\ref{fig:eval}(a) shows the fraction of instances whose IoU
reaches each threshold.

\begin{figure*}[t]
    \centering
    \includegraphics[width=1\linewidth]{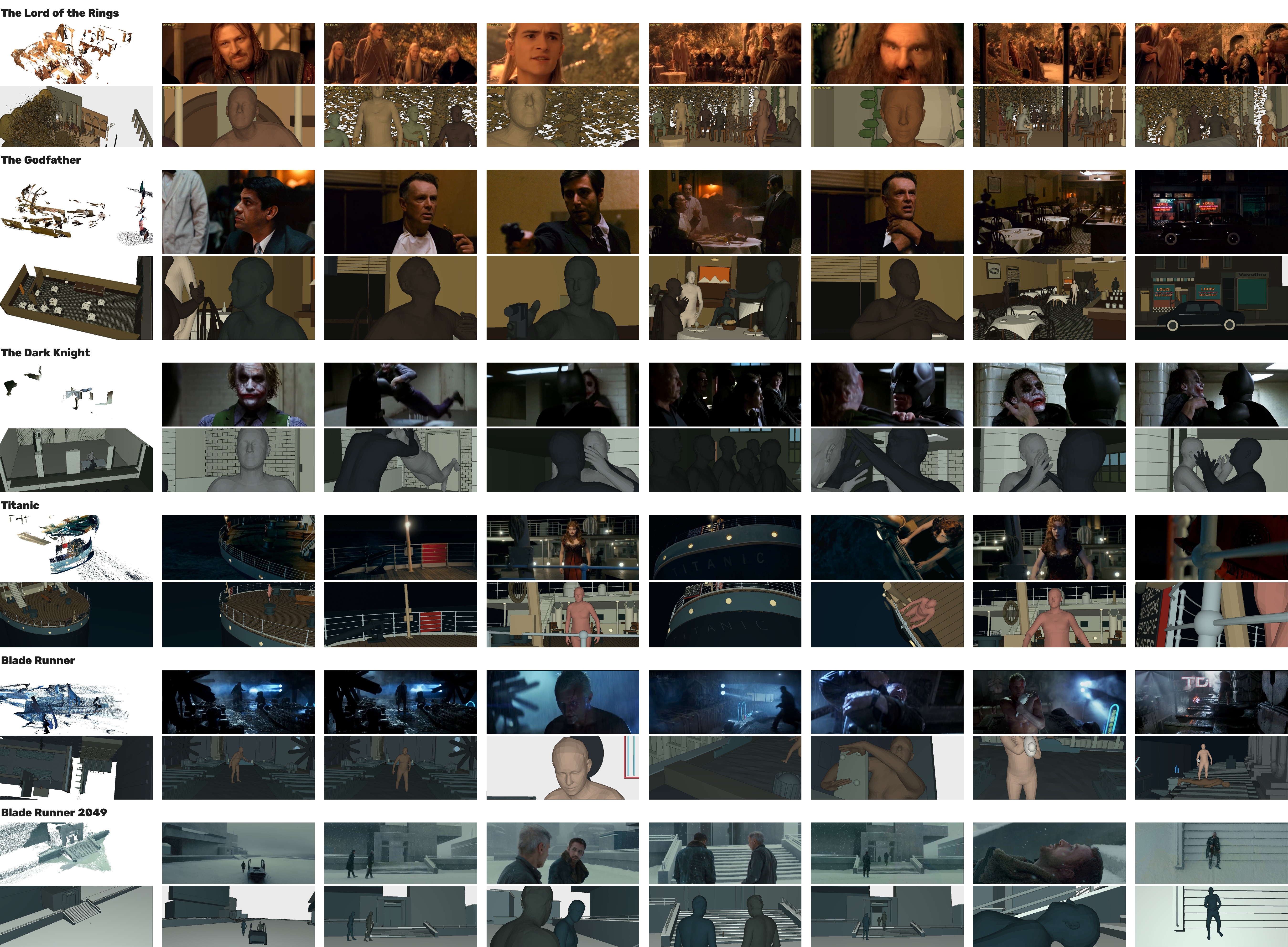}
    \caption{Qualitative reconstructions results across films. For each film, the leftmost column shows the reconstructed point cloud above and the 3D world below. The remaining columns pair original film frames (top) with renders from the corresponding recovered cameras (bottom).}
    \label{fig:placeholder}
\end{figure*}

\paragraph{Depth agreement (M2).}
For object pixels, we compare the camera-to-surface distance
obtained by ray casting into the world with the corresponding
distance from Pi3X.
The relative discrepancy is
\begin{equation}
e =
\frac{
\left|d_{\mathrm{world}}-d_{\mathrm{Pi3X}}\right|
}{
d_{\mathrm{Pi3X}}
},
\label{eq:eval_depth}
\end{equation}
where both distances are measured from the camera to the surface.
A ray that misses the world receives infinite error.
We summarize each shot by its median discrepancy.
Figure~\ref{fig:eval}(b) shows the fraction of shots below each
error threshold.

\paragraph{Cross-shot consistency (M3).}
For each static object shared by two shots, we transform its
reconstructed point sets into the shared world and compute the
normalized gap $g$ defined in Section~\ref{sec:joint}.
We take the smaller of the two directed median nearest-neighbour
distances and divide it by the median camera-to-point distance
pooled across both shots.
Each shared object contributes one value, so a shot pair
containing multiple shared objects contributes multiple entries.
We evaluate 53 pair--object instances from 39 shot pairs outside
the final joint-reconstruction groups.
These pairs were not used to accept joint registrations,
providing a check of consistency beyond the registered groups.
Figure~\ref{fig:eval}(c) shows the fraction of instances below
each gap threshold.

\paragraph{Results.}
Perspective-guided revision improves silhouette alignment,
increasing mean object IoU from 0.19 to 0.22.
The full method produces the largest gains in depth agreement
and cross-shot consistency: the median of the per-shot depth
discrepancies decreases from 33\% to 5\%, while the fraction of
cross-group pair--object instances satisfying $g \leq 0.1$
increases from 21\% to 62\%.
These improvements show how geometric reconstruction and world
review bring local observations into closer agreement within
the shared scene.

\subsection{Agreement with Real Filming Locations}
\label{sec:location_eval}

\paragraph{Film--scan reference collection.}
To compare reconstructed worlds with independent physical evidence,
we search for films shot at identifiable real locations and retrieve
available 3D surveys of those locations. Our search catalog comprises
23 candidate scene records from 21 films. Alongside these records,
we assemble 11 scan-derived point clouds from Open Heritage 3D,
covering architectural interiors, building exteriors, and public
spaces. We standardize the scans into lightweight PLY files while
retaining their source coordinates, provenance, and licensing
information.

The selection prioritizes on-location footage that preserves the
site's physical layout. We exclude candidate excerpts whose
relevant structures depend on evident CGI, set substitution, or
compositing, and check whether the scans cover persistent
architecture visible in the film.

\paragraph{Spatial comparison.}

Films selectively frame actions and subjects, while architectural
surveys cover a broader region. We therefore compare corresponding
structures within the areas shown in the film. Whole-scene distance
and completeness measures would also reflect differences in coverage.

\begin{figure*}[t]
    \centering
    \includegraphics[width=1\linewidth]{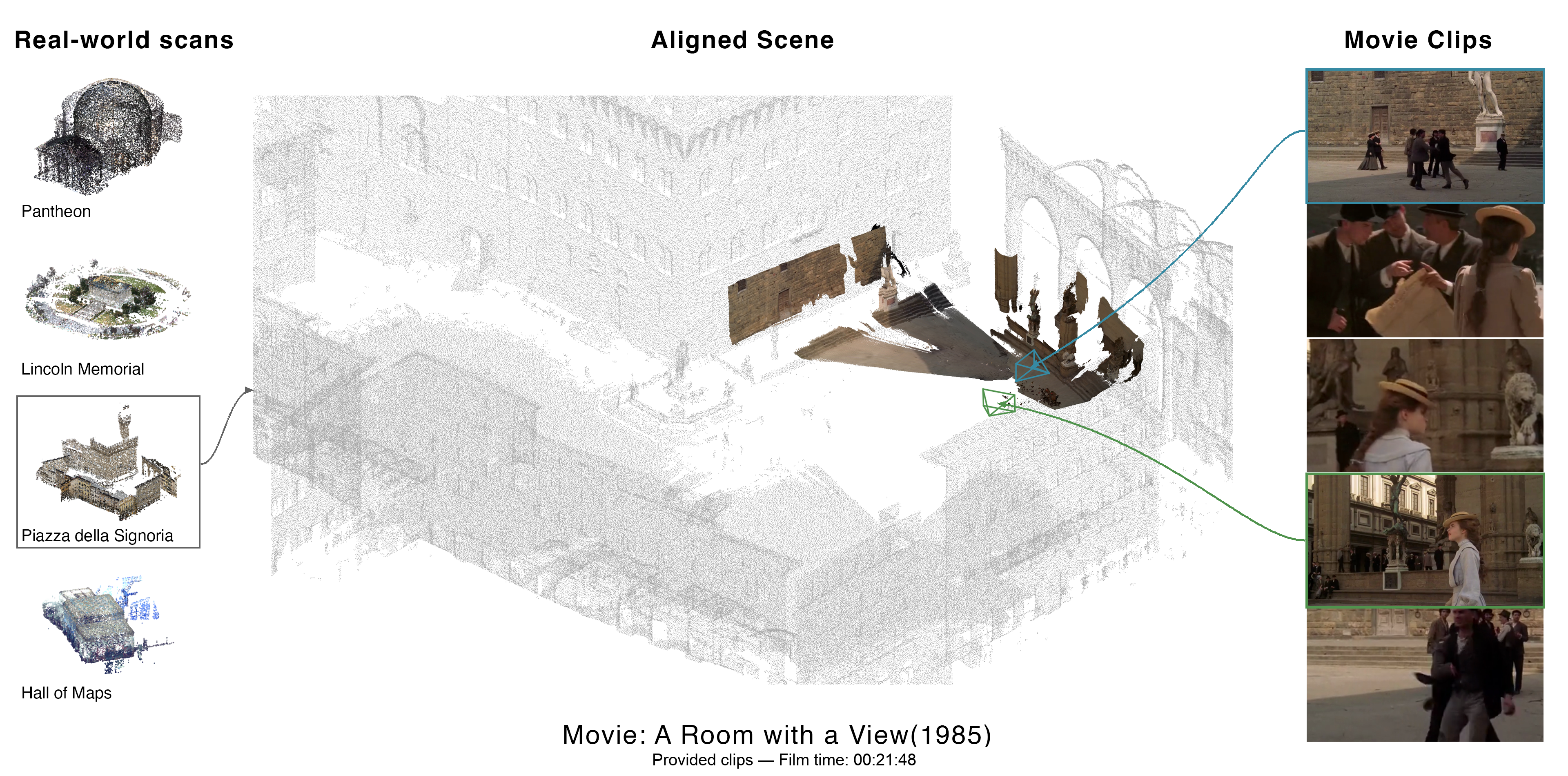}
\caption{
Comparison with a real filming location.
Left: reference scans from the film--scan collection.
Center: reconstructed film observations aligned with the
Piazza della Signoria scan.
Right: corresponding frames from
\emph{A Room with a View} (1985).
Colored lines connect film views to their camera locations.
}
    \label{fig:location}
\end{figure*}

We use qualitative overlays to examine corresponding buildings,
platforms, passages, and other persistent structures within the
shared region. The comparisons focus on recognizable local
geometry and the placement of reconstructed regions within the
physical setting. Figure~\ref{fig:location} shows an example from \emph{A Room with a View} (1985), with reconstructed observations placed within the Piazza della Signoria scan.
The film concentrates on a few localized areas of the square. Within these areas, the reconstructed point clouds occupy
the corresponding locations in the reference scan and broadly match the shapes of the observed surfaces.
The displayed cameras connect the source film views to these reconstructed regions, showing how separate shots occupy a shared physical setting.

\section{Conclusion and Future Directions}
\label{sec:conclusion}

We presented Film2World, a framework for reconstructing a shared
world from edited films. Semantic reasoning connects observations
across cuts, while geometric reconstruction measures and tests
their spatial relationships. Together, they turn the space and
events communicated by a film into an explicit representation
of scene geometry, people, and cameras.
Our evaluation shows improved silhouette alignment, depth
agreement, and cross-shot consistency as geometric evidence
is incorporated into the world.
This provides a way to inspect and render a film's inferred
spatial structure across its different views.

\paragraph{Limitations.}
Films can deliberately leave spatial relationships ambiguous.
Through framing and editing, filmmakers shape the viewer's
perception of space, sometimes supporting several possible
interpretations of the same scene.
Our reconstruction expresses one interpretation as a shared
world. Representing the distribution of plausible worlds,
and how it relates to viewers' spatial interpretations,
remains an open direction.

Also, our initial completion experiments explore how reconstructed
observations can guide the generation of missing detail.
A central challenge is the interaction between geometric
guidance and semantic consistency.
Even when the overall layout is well recovered, a small
geometric or camera misalignment can introduce incorrect
structure into the rendered guidance.
Sparse observed points provide local detail, but leave the
semantic organization of the gaps unspecified.
Further work is needed to combine these observations with
the inferred scene structure so that completion preserves
both spatial alignment and the meaning of the scene.

\paragraph{Future directions.}
The reconstructed world also supports new views of the
events in a film. A virtual camera placed at a reconstructed
character's eye position and oriented with the head could
produce first-person views along the character's motion.
Such views would connect observed actions with the spatial
context experienced by a participant.
More broadly, reconstructed films could form structured
collections of human motion, object relationships, and
interactions across diverse settings.
These representations offer a potential source of supervision
for embodied AI and robotics, including systems that learn
to understand and interact with people.
\section*{LLM Usage Statement}

AI assistants supported code implementation and manuscript
preparation. The research questions, concepts, and methodological
design originated with the authors. All AI-assisted code and
text were reviewed by the authors, who take responsibility
for the final work.

{
    \small
    \bibliographystyle{ieeenat_fullname}
    \bibliography{main}

@String(CVPR= {IEEE Conf. Comput. Vis. Pattern Recog.})

@String(ICCV= {Int. Conf. Comput. Vis.})

@String(ICLR = {Int. Conf. Learn. Represent.})

@String(CVPR  = {CVPR})

@String(ICCV  = {ICCV})

@String(ICLR  = {ICLR})

@article{smith2012continuity,
  author = {Smith, Tim J.},
  title = {The Attentional Theory of Cinematic Continuity},
  journal = {Projections},
  volume = {6},
  number = {1},
  pages = {1--27},
  year = {2012},
  doi = {10.3167/proj.2012.060102}
}

@inproceedings{schonberger2016sfm,
  author = {Sch\"onberger, Johannes L. and Frahm, Jan-Michael},
  title = {Structure-from-Motion Revisited},
  booktitle = {Proceedings of the IEEE Conference on Computer Vision and Pattern Recognition},
  pages = {4104--4113},
  year = {2016}
}

@inproceedings{wang2024dust3r,
  author = {Wang, Shuzhe and Leroy, Vincent and Cabon, Yohann and Chidlovskii, Boris and Revaud, J\'er\^ome},
  title = {{DUSt3R}: Geometric {3D} Vision Made Easy},
  booktitle = {Proceedings of the IEEE/CVF Conference on Computer Vision and Pattern Recognition},
  pages = {20697--20709},
  year = {2024}
}

@inproceedings{wang2025vggt,
  author = {Wang, Jianyuan and Chen, Minghao and Karaev, Nikita and Vedaldi, Andrea and Rupprecht, Christian and Novotny, David},
  title = {{VGGT}: Visual Geometry Grounded Transformer},
  booktitle = {Proceedings of the IEEE/CVF Conference on Computer Vision and Pattern Recognition},
  pages = {5294--5306},
  year = {2025}
}

@inproceedings{sarkar2023sgaligner,
  author = {Sarkar, Sayan Deb and Miksik, Ondrej and Pollefeys, Marc and Barath, Daniel and Armeni, Iro},
  title = {{SGAligner}: {3D} Scene Alignment with Scene Graphs},
  booktitle = {Proceedings of the IEEE/CVF International Conference on Computer Vision},
  year = {2023},
  url = {https://arxiv.org/abs/2304.14880}
}

@inproceedings{avetisyan2024scenescript,
  author = {Avetisyan, Armen and Xie, Christopher and Howard-Jenkins, Henry and Yang, Tsun-Yi and Aroudj, Samir and Patra, Suvam and Zhang, Fuyang and Frost, Duncan and Holland, Luke and Orme, Campbell and Engel, Jakob and Miller, Edward and Newcombe, Richard and Balntas, Vasileios},
  title = {{SceneScript}: Reconstructing Scenes With An Autoregressive Structured Language Model},
  booktitle = {European Conference on Computer Vision},
  year = {2024},
  url = {https://arxiv.org/abs/2403.13064}
}

@inproceedings{richardson2023texture,
  author = {Richardson, Elad and Metzer, Gal and Alaluf, Yuval and Giryes, Raja and Cohen-Or, Daniel},
  title = {{TEXTure}: Text-Guided Texturing of {3D} Shapes},
  booktitle = {ACM SIGGRAPH 2023 Conference Proceedings},
  year = {2023},
  url = {https://arxiv.org/abs/2302.01721}
}

@inproceedings{pavlakos2022shots,
  author = {Georgios Pavlakos and Jitendra Malik and Angjoo Kanazawa},
  title = {Human Mesh Recovery From Multiple Shots},
  booktitle = {CVPR},
  year = {2022}
}

@inproceedings{zhang2025monst3r,
  author = {Junyi Zhang and Charles Herrmann and Junhwa Hur and Varun Jampani and Trevor Darrell and Forrester Cole and Deqing Sun and Ming-Hsuan Yang},
  title = {{MonST3R}: A Simple Approach for Estimating Geometry in the Presence of Motion},
  booktitle = {ICLR},
  year = {2025}
}

@inproceedings{yang2025space,
  author = {Jihan Yang and Shusheng Yang and Anjali W. Gupta and Rilyn Han and Li Fei-Fei and Saining Xie},
  title = {Thinking in Space: How Multimodal Large Language Models See, Remember, and Recall Spaces},
  booktitle = {CVPR},
  year = {2025}
}

@article{he2026blender,
  author = {Guangzhao He and Rundong Luo and Wei-Chiu Ma and Hadar Averbuch-Elor},
  title = {Thinking in Blender: Staged Executable Inverse Graphics with Vision-Language Models},
  journal = {arXiv:2606.02580},
  year = {2026}
}

@inproceedings{cao2023texfusion,
  author = {Tianshi Cao and Karsten Kreis and Sanja Fidler and Nicholas Sharp and Kangxue Yin},
  title = {{TexFusion}: Synthesizing {3D} Textures with Text-Guided Image Diffusion Models},
  booktitle = {ICCV},
  year = {2023}
}

@article{zacks2009segmentation,
  author = {Zacks, Jeffrey M. and Speer, Nicole K. and Reynolds, Jeremy R.},
  title = {Segmentation in Reading and Film Comprehension},
  journal = {Journal of Experimental Psychology: General},
  year = {2009},
  doi = {10.1037/a0015305}
}

@article{magliano2011continuity,
  author = {Magliano, Joseph P. and Zacks, Jeffrey M.},
  title = {The Impact of Continuity Editing in Narrative Film on Event Segmentation},
  journal = {Cognitive Science},
  year = {2011},
  doi = {10.1111/j.1551-6709.2011.01202.x}
}

@inproceedings{huang2020movienet,
  title = {{MovieNet}: A Holistic Dataset for Movie Understanding},
  author = {Huang, Qingqiu and Xiong, Yu and Rao, Anyi and Wang, Jiaze and Lin, Dahua},
  booktitle = {European Conference on Computer Vision},
  year = {2020},
  url = {https://www.ecva.net/papers/eccv_2020/papers_ECCV/papers/123490681.pdf}
}

@inproceedings{leroy2024mast3r,
  title = {Grounding Image Matching in {3D} with {MASt3R}},
  author = {Leroy, Vincent and Cabon, Yohann and Revaud, J{\'e}r{\^o}me},
  booktitle = {European Conference on Computer Vision},
  year = {2024},
  url = {https://arxiv.org/abs/2406.09756}
}

@misc{pi3xcode,   key = {Pi3X},   year = {2025},
  title = {{Pi3X}: Engineering Update to {Pi3}},
  howpublished = {Official code repository},
  url = {https://github.com/yyfz/Pi3},
  note = {Accessed November 17, 2026}
}

@article{gao2024cat3d,
  title = {{CAT3D}: Create Anything in {3D} with Multi-View Diffusion Models},
  author = {Gao, Ruiqi and Holynski, Aleksander and Henzler, Philipp and Brussee, Arthur and Martin-Brualla, Ricardo and Srinivasan, Pratul P. and Barron, Jonathan T. and Poole, Ben},
  journal = {Advances in Neural Information Processing Systems},
  year = {2024},
  url = {https://cat3d.github.io/}
}

@inproceedings{zhang2025spatialcrafter,
  title = {{SpatialCrafter}: Unleashing the Imagination of Video Diffusion Models for Scene Reconstruction from Limited Observations},
  author = {Zhang, Songchun and Xu, Huiyao and Guo, Sitong and Xie, Zhongwei and Bao, Hujun and Xu, Weiwei and Zou, Changqing},
  booktitle = {Proceedings of the IEEE/CVF International Conference on Computer Vision},
  year = {2025},
  url = {https://franklinz233.github.io/projects/spatialcrafter/}
}

@article{pi3,
  title = {{$\pi^3$}: Permutation-Equivariant Visual Geometry Learning},
  author = {Wang, Yifan and Zhou, Jianjun and Zhu, Haoyi and Chang, Wenzheng and Zhou, Yang and Li, Zizun and Chen, Junyi and Pang, Jiangmiao and Shen, Chunhua and He, Tong},
  journal = {arXiv preprint arXiv:2507.13347},
  year = {2025}
}

@article{smpl,
  title = {{SMPL}: A Skinned Multi-Person Linear Model},
  author = {Loper, Matthew and Mahmood, Naureen and Romero, Javier and Pons-Moll, Gerard and Black, Michael J.},
  journal = {ACM Transactions on Graphics},
  volume = {34}, number = {6}, pages = {248:1--248:16},
  year = {2015}
}

@inproceedings{nlf,
  title = {Neural Localizer Fields for Continuous {3D} Human Pose and Shape Estimation},
  author = {S{\'a}r{\'a}ndi, Istv{\'a}n and Pons-Moll, Gerard},
  booktitle = {Advances in Neural Information Processing Systems},
  year = {2024}
}

@inproceedings{vposer,
  title = {Expressive Body Capture: {3D} Hands, Face, and Body from a Single Image},
  author = {Pavlakos, Georgios and Choutas, Vasileios and Ghorbani, Nima and Bolkart, Timo and Osman, Ahmed A. A. and Tzionas, Dimitrios and Black, Michael J.},
  booktitle = {Proceedings of the IEEE/CVF Conference on Computer Vision and Pattern Recognition},
  year = {2019}
}

@article{sam3,
  title = {{SAM 3}: Segment Anything with Concepts},
  author = {Carion, Nicolas and Gustafson, Laura and Hu, Yuan-Ting and Debnath, Shoubhik and Hu, Ronghang and Suris, Didac and Ryali, Chaitanya and Alwala, Kalyan Vasudev and Khedr, Haitham and Huang, Andrew and Lei, Jie and Ma, Tengyu and Guo, Baishan and Kalla, Arpit and Marks, Markus and Greer, Joseph and Wang, Meng and Sun, Peize and R{\"a}dle, Roman and Afouras, Triantafyllos and Mavroudi, Effrosyni and Xu, Katherine and Wu, Tsung-Han and Zhou, Yu and Momeni, Liliane and Hazra, Rishi and Ding, Shuangrui and Vaze, Sagar and Porcher, Francois and Li, Feng and Li, Siyuan and Kamath, Aishwarya and Cheng, Ho Kei and Doll{\"a}r, Piotr and Ravi, Nikhila and Saenko, Kate and Zhang, Pengchuan and Feichtenhofer, Christoph},
  journal = {arXiv preprint arXiv:2511.16719},
  year = {2025}
}

@inproceedings{vace,
  title = {{VACE}: All-in-One Video Creation and Editing},
  author = {Jiang, Zeyinzi and Han, Zhen and Mao, Chaojie and Zhang, Jingfeng and Pan, Yulin and Liu, Yu},
  booktitle = {Proceedings of the IEEE/CVF International Conference on Computer Vision},
  year = {2025}
}
}

\end{document}